\pdfoutput=1
\documentclass[10pt,journal]{IEEEtran}
\usepackage{graphicx,amsmath,amssymb,booktabs,array}
\usepackage{microtype}
\usepackage{hyperref}
\hypersetup{hidelinks,pdfauthor={Xiaoyu Xu}}
\newcommand{\BTRindicator}{\mathbf{1}}
\newcommand{\BTRexpectation}{\mathbb{E}}
\newcommand{\BTRtabspace}{\footnotesize\setlength{\tabcolsep}{3pt}\renewcommand{\arraystretch}{1.09}}
\newtheorem{proposition}{Proposition}
\makeatletter
\newcommand{\BTRsetfigurecaption}{\def\@captype{figure}}
\makeatother
\makeatletter
\newcommand{\BTRsettablecaption}{\def\@captype{table}}
\makeatother
\hypersetup{pdftitle={Beyond Task Routing: Conditional Feasible Motion Families for Humanoid Locomotion},pdfsubject={Humanoid locomotion, physical viability and support transitions}}
\begin{document}
\title{Beyond Task Routing: Conditional Feasible Motion\\Families for Humanoid Locomotion}
\author{Xiaoyu Xu%
\thanks{Xiaoyu Xu is with the School of Control Science and Engineering, Shandong University, Jinan 250061, China, and also with the Key Laboratory of Machine Intelligence and System Control, Ministry of Education, China.}}
\IEEEaftertitletext{%
  \vspace*{-1.05\baselineskip}%
  \begin{minipage}{\textwidth}
    \centering
    \includegraphics[width=.975\linewidth]{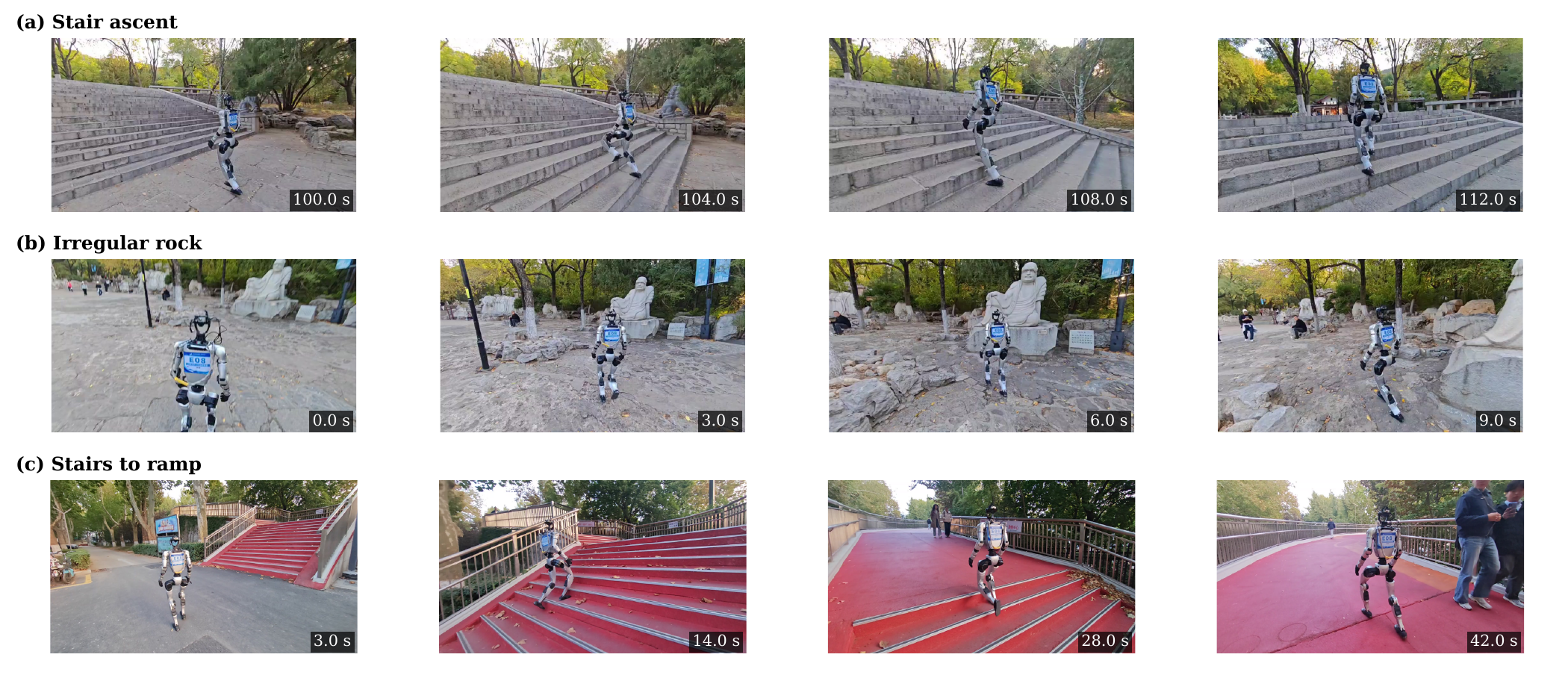}\par
    \BTRsetfigurecaption
    \caption{Online swing selection on a Unitree G1 during (a) stair ascent, (b) traversal of irregular rock, and (c) a transition from stairs to a ramp. The handoff schedule is fixed. Each sequence has its own time origin.}
    \label{fig:1}
  \end{minipage}\par\vspace{1.1\baselineskip}%
}
\maketitle

\begin{abstract}
Humanoid locomotion on mountain trails remains challenging because a swing that clears one step can leave the robot unable to reach the next foothold. We present a learning-based framework for all-terrain humanoid locomotion that selects motions according to their predicted effects on successive supports. A conditional feasible motion family captures which closed-loop trajectories complete a route for a given body state, terrain geometry, and command. Coordinate-conditioned supervision preserves distinct swings during policy transfer. Trained on paired executions, our selectors use depth and proprioceptive histories to predict which swing or expert will sustain walking beyond the obstacle. In simulation, changing the approach velocity can reverse which swing succeeds on the same terrain. Lateral foot placement also recovers routes missed by varying swing amplitude alone. In outdoor trials with online swing selection and scheduled expert handoff, a Unitree G1 climbed and descended stairways on Mount Tai, negotiated uneven stone steps, and traversed paved slopes. These results highlight the importance of anticipating stability after touchdown when selecting a motion for uneven terrain.
\end{abstract}
\begin{IEEEkeywords}
Humanoid locomotion, conditional feasible motion families, foot placement, motion transfer, policy selection.
\end{IEEEkeywords}
\section{Introduction}\label{sec:intro}
\IEEEPARstart{H}{umanoid} robots traversing mountain trails must adapt to abrupt changes in foothold height, width, and slope. During ascent, the swing foot must clear the edge of a step and land far enough onto the tread to bear weight. During descent, the robot must control its forward momentum as it transfers weight to a lower foothold. At the transition from stairs to a ramp in Fig.~\ref{fig:1}(c), the final swing over the riser determines how the robot loads the inclined surface. A loss of balance several steps later can originate in a swing that appeared successful at touchdown.

Perceptive locomotion systems can classify terrain and route control to an expert trained for the observed surface~\cite{dog,ly}. Policy-dependent traversability further accounts for the capabilities of the selected controller~\cite{yan}. For a biped, however, the steps available to maintain balance also depend on momentum, contact timing, and whole-body motion~\cite{koolen,khadiv,ding}. This dependence persists when a robot switches between specialized controllers~\cite{hoeller,tidd}. Even with a fixed handoff schedule, the receiving controller inherits the position and velocity produced by the preceding swing.

The central question is whether a single motion can serve all approaches to a given terrain. A small swing amplitude may suffice at low speed, while a faster approach to the same stair may require a larger swing. If the sets of successful swings at these speeds are disjoint, even perfect terrain recognition cannot resolve the choice. The selector must also account for the robot's state before the step.

A separate difficulty arises when none of the available swings succeeds. Movement primitives and motion manifolds represent variations of a skill~\cite{promp,emmp,mmp}, and gait interpolation adapts walking patterns to discrete footholds~\cite{nguyen}. The usefulness of such variation depends on which constraint limits the step. On a narrow tread displaced to one side, increasing swing amplitude may clear the edge while leaving the sole outside the support area. A lateral adjustment can help if its effect on foot motion cannot be reproduced by changing swing amplitude. Feedback and contact can alter both responses, so their independence must be assessed on executed trajectories.

In this article, we propose a framework for all-terrain humanoid locomotion based on \emph{conditional feasible motion families}. For a given body state, terrain geometry, and command, the family consists of the closed-loop trajectories that complete the route. We parameterize swing amplitude and lateral placement separately. To preserve swing variation during policy transfer, we condition supervision on the requested amplitude. Paired executions from the same initial state reveal the relative value of each choice. The selector uses depth and proprioceptive histories to anticipate how each choice affects later supports, including stability after the robot leaves the obstacle.

The main contributions of this article are as follows.
\begin{enumerate}
\item We derive an intersection criterion that characterizes when terrain alone suffices for motion selection. We distinguish failures caused by limited candidate coverage from those caused by selection errors.
\item We establish conditions under which executed swings preserve coordinate order and admit accurate local interpolation. A rank criterion identifies when lateral placement adds an independent direction of motion.
\item We develop a coordinate-conditioned transfer method and train selectors to anticipate stability across successive supports. We evaluate swing and expert selection in simulation and validate online swing selection with a Unitree G1 on mountain trails.
\end{enumerate}
\section{Related Work}\label{sec:related}
\subsection{Terrain Routing and Dynamic Feasibility}
A terrain classifier associates observations with surface classes~\cite{dog}. An expert router can use these classes to allocate control authority and refine footholds~\cite{ly}. Policy-dependent traversability estimates whether a particular controller can negotiate the terrain~\cite{yan}. A complementary line of work studies how the current dynamical state limits the recovery steps available to a biped~\cite{koolen} and how timing and angular momentum regulation change those limits~\cite{khadiv,ding}.

These perspectives meet at a controller transition. Specialist policies can traverse successive obstacles~\cite{hoeller}, and transition predictors can identify suitable switching states~\cite{tidd}. Our formulation also applies when the transition time and the identity of the next expert are fixed. In this case the question is whether a change to the preceding swing gives the receiving expert a state from which it can complete the route.

\subsection{Motion Representations and Closed-Loop Execution}
Probabilistic movement primitives encode distributions over trajectories~\cite{promp}. Motion manifold primitives represent multiple solutions to a task~\cite{emmp}, and MMP++ studies geometric distortion in parametric curve representations~\cite{mmp}. Gait interpolation offers a way to adapt optimized walking patterns to discrete terrain~\cite{nguyen}. Adversarial skill embeddings~\cite{ase} and terrain-conditioned generative priors~\cite{tgmp} provide learned representations of motion variation. Energy-constrained walking further illustrates how the required foot lift varies between level ground and stairs~\cite{eco}.

Our analysis concerns variation after the feedback policy and contact dynamics have acted on the command. We compare registered trajectories at matched starts, including the motion of joints outside the directly actuated correction. This permits separate tests of coordinate order, interpolation accuracy, and the feasibility of the resulting route.

\subsection{Perception, Transfer, and Outcome Prediction}
Recurrent fusion~\cite{miki} and attention-based map encoding~\cite{ame} preserve information about terrain as it passes out of view. Foothold queries~\cite{foot,watch} and sole coverage rewards~\cite{beam} relate that terrain to prospective contacts. Privileged supervision~\cite{agarwal,sun} and motion matching~\cite{wu} help perceptive controllers acquire the skills needed for complex terrain~\cite{extreme,hiking}. World models can predict observations and rewards beyond the current step~\cite{wm}.

We use paired executions to supervise the relative value of motions available at a common decision point. The target depends on whether the robot subsequently leaves the obstacle and remains stable. This lets us examine the contribution of body history to a choice while keeping the recorded outcomes of the underlying controllers fixed.
\section{Multi-Dimensional Conditional Feasible Motion Families}\label{sec:form}
\subsection{From Motion Coordinates to Feasible Executions}
Let $\chi=(\mathbf x,G,\mathbf c)$ denote the incoming body and controller state, the terrain geometry, and the motion command. Fix the policy, timing, and disturbances. For $\mathbf z\in\Omega\subset\mathbb R^d$, let $\Phi_\chi(\mathbf z)$ be the closed-loop trajectory. Success $Y_\chi(\mathbf z)=1$ requires exit and survival in bounds through $T$. Define
\begin{equation}
 \begin{aligned}
 \mathcal Z_f(\chi)&=\{\mathbf z\in\Omega:Y_\chi(\mathbf z)=1\},\\
 \mathcal M(\chi)&=\{\Phi_\chi(\mathbf z):\mathbf z\in\mathcal Z_f(\chi)\}.
 \end{aligned}\label{eq:rollout}
\end{equation}
An intervention on $\mathbf x$ can change $\mathcal Z_f$ even at fixed $G,\mathbf c$. For swing amplitude and lateral placement, $\mathbf z=(z_{\rm sw},\delta_y)^\top$. The scalar sweep uses $(z,0)$.

Changes in contact can break smoothness~\cite{kong2024}. On a branch with fixed contact order $\sigma$, the registration map $\mathcal R_\sigma$ aligns swing phases and retains physical units. Write $\Psi_\chi=\mathcal R_\sigma\circ\Phi_\chi$. For two coordinates, a smooth rank-two response at an interior point with positive continuous route margins yields a local surface of registered feasible swings~\cite{lee2013} (Appendix~\ref{app:response}). Here the dimension refers to the image of a continuous coordinate neighborhood. A finite set of sampled motions alone does not establish the dimension of that image. On the scalar branch $U_\sigma$, set $\Psi(z)=\Psi_\chi(z,0)$.

\begin{figure*}[!t]\centering
\includegraphics[width=1\linewidth]{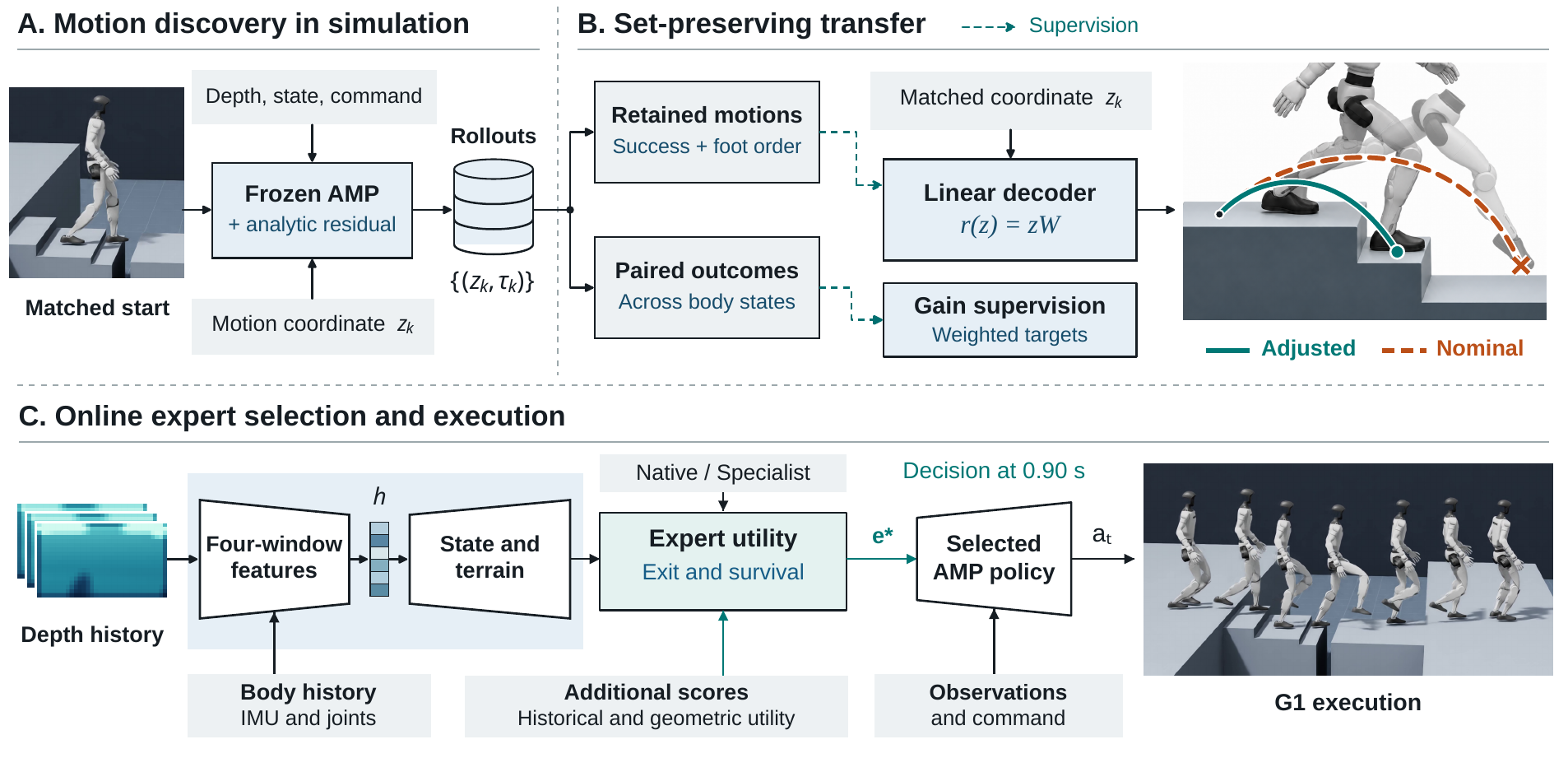}
\caption{Motion transfer and selection. (A) Matched starts isolate the effect of swing amplitude. (B) The decoder maps the requested amplitude to a residual sequence. (C) In simulation, the selector chooses a feedback policy at 0.90~s. On the physical G1 the handoff is scheduled and the online decision selects swing amplitude.}\label{fig:2}
\end{figure*}

\subsection{A Test Against Two Trajectory Templates}
With spacing $h>0$ on one branch, set $X_j=\Psi(z_0+(j-4)h)$ for $j=0,\ldots,8$. Even indices predict the four odd indices $J=\{1,3,5,7\}$. For a Euclidean trajectory norm, define
\begin{align}
 E_I^2 &= \tfrac14\sum_{j\in J}
 \left\|X_j-\tfrac12(X_{j-1}+X_{j+1})\right\|^2,\label{eq:inter}\\
 E_2^2 &= \min_{p,q}\tfrac14\sum_{j\in J}
 \min\{\|X_j-p\|^2,\|X_j-q\|^2\}.\label{eq:two}
\end{align}
The templates $p,q$ have access to all four targets and can take arbitrary values in trajectory space. The interpolant uses only the neighboring even-indexed samples. Thus $E_2$ measures how well a pair of templates can summarize the targets even after observing them. The inequality $E_I<E_2$ tests whether the coordinate predicts variation that such a representation loses.

\begin{proposition}[Local prediction gap]\label{prop:chart}
Let $m_k(z)$ be signed route margins whose joint nonnegativity implies success. Let each $m_k$ be $L_k$-Lipschitz and positive at $z_0$. On $[z_0-4h,z_0+4h]\subset U_\sigma$, assume $4hL_k<m_k(z_0)$ for all $k$ and $\Psi$ is continuously differentiable with
\begin{equation}
 v=\Psi'(z_0),\ s=\|v\|>0,\quad
 \sup_z\|\Psi'(z)-v\|\leq\eta s,\ \eta<\tfrac12.
 \label{eq:cone}
\end{equation}
The interior image is a viable one-dimensional manifold patch. The sampled response satisfies
\begin{equation}
 E_I\leq\eta sh,\qquad E_2\geq(1-\eta)sh .
 \label{eq:gap}
\end{equation}
Pairing the four midpoint predictions with the four measured trajectories in coordinate order uniquely minimizes squared error over all permutations.
\end{proposition}
\begin{IEEEproof}
All margins remain positive. Projection along $v/s$ has derivative at least $(1-\eta)s$, yielding a strictly increasing scalar coordinate and hence a graph~\cite{lee2013}. Subtracting the tangent leaves a function with derivative norm at most $\eta s$. Each midpoint error is therefore at most $\eta sh$.

In projection, successive odd samples are separated by at least $d=2(1-\eta)sh$. For any cluster of $m$ such points, its squared error about its mean is the sum of squared pair distances divided by $m$, at least $d^2m(m^2-1)/12$. Splitting four points into two clusters minimizes this bound at sizes two and two, giving total error at least $d^2$. Projection cannot increase error. Taking the root mean square gives~\eqref{eq:gap}.

For the ordering claim, write $P_j=(X_{j-1}+X_{j+1})/2$. Each forward secant of $X$ or $P$, divided by its coordinate increment, lies within $\eta s$ of $v$ by integration and averaging. The inner product of any two such secants is at least $[(1-\eta)^2-\eta^2]s^2>0$ by resolving them along and normal to $v$. For $j<k$ and $a<b$, correcting a reversed match reduces total squared error by
\begin{equation}
 2\langle P_k-P_j,X_b-X_a\rangle>0.
 \label{eq:order}
\end{equation}
Removing all inversions gives the unique minimum.
\end{IEEEproof}

The proposition gives sufficient conditions for both ordering and an interpolation advantage. Observing the correct order alone does not imply the error bound. Appendix~\ref{app:bounds} quantifies the perturbations that preserve each property separately.

\subsection{Candidate Coverage and Selection Errors}
Write $Y_i=Y_{\chi_i}$ for the outcome at state $i$. For a finite set $\mathcal Z\subset\Omega$, let $A_i(\mathcal Z)=\mathcal Z\cap\mathcal Z_f(\chi_i)$ and $\mathcal C(\mathcal Z)=\{i:A_i(\mathcal Z)\ne\varnothing\}$. Given depth and body histories $h_t=(H_d,H_b)$ at a fixed command, choose
\begin{equation}
 \mathbf z^*\in\arg\max_{\mathbf z\in \mathcal Z}\widehat U(H_d,H_b,\mathbf z),
 \label{eq:choose}
\end{equation}
where $\widehat U$ estimates the utility of a candidate from the observations available before its execution.

\begin{proposition}[Feasibility of terrain-based assignment]\label{prop:routing}
Let $u_i$ be the terrain label at start $i$. A rule assigning a single candidate to each label succeeds on every covered start if and only if
\begin{equation}
 \bigcap_{i\in\mathcal C(\mathcal Z):\,u_i=u} A_i(\mathcal Z)\ne\varnothing
 \label{eq:intersection}
\end{equation}
for every label represented among the covered starts.
\end{proposition}
\begin{IEEEproof}
A successful assignment must belong to $A_i(\mathcal Z)$ at each covered start bearing its label, so it belongs to their intersection. Conversely, choosing any member of the intersection for each represented label gives a successful assignment on all covered starts.
\end{IEEEproof}

For a pair $P=\{a,b\}$, opposite signs of $g_i=Y_i(a)-Y_i(b)$ within a label violate~\eqref{eq:intersection}. The conditional difference in success probabilities equals $\BTRexpectation[g\mid h_t]$. Choosing $a$ if this difference is positive and $b$ otherwise therefore minimizes expected misses among rules using $h_t$. This decision requires the sign of the conditional gain even when the physical state is only partially observed.

For the same $n$ starts, let $R=|\mathcal C(\mathcal Z)\setminus\mathcal C(P)|$ and $L=|\mathcal C(P)\setminus\mathcal C(\mathcal Z)|$. A rule $p_{\mathcal Z}$ misses $M_{p_{\mathcal Z}}$ covered starts by choosing a failing candidate. Its empirical success rate satisfies $n\widehat V(p_{\mathcal Z})=|\mathcal C(\mathcal Z)|-M_{p_{\mathcal Z}}$. Subtracting the corresponding identity for $P$ gives
\begin{equation}
 n[\widehat V(p_{\mathcal Z})-\widehat V(p_P)]=R-L+M_{p_P}-M_{p_{\mathcal Z}}.
 \label{eq:miss}
\end{equation}
For an expansion containing $P$, $L=0$ and coverage increases by $R/n$. The online success rate improves precisely when the increase in missed opportunities is smaller than $R$. For an unchanged set, any gain comes entirely from reducing selection errors. We use this identity to interpret the coverage and selection experiments separately.
\section{Motion Transfer and Selection}\label{sec:method}
The control architecture separates the motion available to the robot from the rule that selects it. The residual decoder specifies a swing within a scheduled sequence of feedback policies. The swing selector acts before the residual begins. In a separate setting, the expert selector determines which policy controls the robot after the approach.
\subsection{Control Architecture}
We train two controllers with adversarial motion priors (AMP)~\cite{amp} and freeze them before learning the selector (Fig.~\ref{fig:2}). Native AMP handles general walking. Specialist AMP is trained for staggered supports. Each controller combines 128 features from $8\times18\times32$ depth samples with 768 entries from eight ticks of angular velocity, projected gravity, commands, joint positions and velocities, and previous actions. A gated actor with four internal branches maps these features to 29 scaled joint offsets.

\subsection{Preserving a Family of Swing Residuals}
At control tick $t$, the scheduled controller supplies a base action $a_t^{\rm base}$. We superimpose corrections for swing amplitude and lateral placement.
\begin{equation}
 a_t(\mathbf z)=a_t^{\rm base}+z_{\rm sw}r_t^{\rm sw}+\delta_yr_t^{\rm lat}.
 \label{eq:action}
\end{equation}
The swing amplitude $z_{\rm sw}$ is dimensionless. A positive displacement $\delta_y$ requests a leftward shift in the approach frame. The gain $r_t^{\rm lat}$ converts this request to joint action per meter. Feedback and contact determine the displacement realized at touchdown. The scalar sweep sets $\delta_y=0$, $z_{\rm sw}=z$, and $r_t^{\rm sw}=r_t$. Native acts through tick 44, followed by Specialist at tick 45. Sustained stop commands gradually restore Native. For $k=t-32-d$ with delay $d$ (nominally zero) and joint scale $s_j$, the teacher pulse is zero outside its window and satisfies
\begin{equation}
 s_jr^{\rm teach}_{t,j}=b_j\sin^2(\pi k/24),\quad 0\le k<24 .
 \label{eq:pulse}
\end{equation}
Only right hip pitch, knee flexion, and ankle pitch have nonzero coefficients, respectively $(-0.220,0.220,-0.035)$~rad.

For transfer, we match predecision histories and retain successful executions with consistent foot order (Fig.~\ref{fig:2}B). Subtracting the base actions gives the residual sequence $D_{iz}\in\mathbb R^{24\times29}$ at start $i$. We stack the vectorized sequences as rows of a data matrix, project the rows onto its leading right singular vector without centering, and scale the projections $\tilde z_{iz}$ to average one at $z=1$. The Coordinate-Specific Target yields
\begin{equation}
 W=\arg\min_{W'}\sum_{i,z}\|D_{iz}-\tilde z_{iz} W'\|_F^2,
 \qquad r_t=W_{k,:}.\label{eq:decode}
\end{equation}
The decoder applies the row of $W$ corresponding to the current phase and sets $r_t=0$ outside the pulse. On hardware we store the scaled sequences for the deployed coordinates. This implementation is exact at those coordinates (Appendix~\ref{app:bounds}). Equation~\eqref{eq:inter} evaluates interpolation of the resulting trajectories offline.
\subsection{State-Conditioned Swing Amplitude Selection}\label{sec:swing}
Only starts with unequal outcomes contribute to selection errors in~\eqref{eq:miss}. We execute $z_s=0.375$ and $z_\ell=0.625$ from a common history. Both lie between training coordinates. Let $g_i=Y_i^s-Y_i^\ell$. The target vector encodes signed gain, disagreement, and joint failure.
\begin{equation}
 \mathbf t_i=\big(g_i,\ 0.45|g_i|,\ 0.35(1-Y_i^s)(1-Y_i^\ell)\big)^\top .
 \label{eq:targets}
\end{equation}
The last term distinguishes two failures from two successes, which both give zero gain.

We observe windows ending at 0.50 and 0.64~s, before the first nominal nonzero correction at 0.66~s. For each window, the latest two depth frames yield a 41-dimensional descriptor with 18 central row means, 17 adjacent differences, and six lateral contrasts. Concatenating the later descriptor and its change gives 82 features. Another 96 summarize commands, angular velocity, projected gravity, sagittal leg motion, previous actions, and body response.

We train extremely randomized trees~\cite{extratrees} with weights $w_i^{(0)}(1+2|g_i|)$, tripling the initial weight $w_i^{(0)}$ on states where only one swing succeeds. This weighting changes the magnitude of the gain. To recover the scale of the original conditional mean, let $m$ and $d$ be the means of $g$ and $|g|$ in a leaf under the original weights. The weighted means of the first two targets are $a=3m/(1+2d)$ and $b=0.45(3d)/(1+2d)$. Eliminating $d$ gives $m=a/(3-2b/0.45)$. We select $z_s$ if the corrected gains average to a positive value across trees, and $z_\ell$ otherwise.

\subsection{Continuation-Aware Expert Selection}\label{sec:expertchoice}
After a common approach under Native, the expert selector commits to Native ($N$) or Specialist ($S$) for the remainder of the route. Depth and body histories $h=(h_d,h_b)$ end at 0.18, 0.42, 0.66, and 0.90~s. We decide before the action at tick 45. Only the underlying controllers receive explicit commands in this experiment.

\subsubsection{Geometry and incoming state}
Kernel ridge regression~\cite{kr} maps depth to layout--offset scores. We take the layout with the largest summed score and normalize calibrated Gaussian likelihoods over its five offsets. We average the development success rates $\bar Y_{\gamma,e}$ of expert $e$ over geometry cells $\gamma$ using these weights $p_\gamma$.
\begin{equation}
 G_e=\sum_{\gamma}p_\gamma\bar Y_{\gamma,e}.\label{eq:geo}
\end{equation}
A second regressor uses $K_d+0.4K_b+500K_{\rm pix}$ to estimate relative position, yaw, horizontal velocity, roll, and pitch. Here $K_d$ compares pooled depth, edges, and temporal changes, $K_b$ compares body histories, and $K_{\rm pix}$ is the normalized inner product of mean depth images. Simulator states supervise these seven outputs during training.

\subsubsection{Exit and subsequent stability}
For each layout and expert, logistic models use approach state and its interactions with offset. All development trials train $q_{e\gamma}=\Pr(E=1\mid e,\gamma,h)$ for reaching the exit. Only development trials with confirmed exits train $r_{e\gamma}=\Pr(B=0\mid E=1,e,\gamma,h)$ for subsequent failure, where $B$ denotes survival in bounds. Thus
\begin{align}
 q_e&=\sum_\gamma p_\gamma q_{e\gamma},\qquad
 L_e=\sum_\gamma p_\gamma q_{e\gamma}r_{e\gamma},\label{eq:exit}\\
 R_e&=q_e-L_e=\sum_\gamma p_\gamma q_{e\gamma}(1-r_{e\gamma}).\label{eq:continuation}
\end{align}
Here $L_e$ is the joint probability of reaching the exit and subsequently failing. Weighting each conditional failure probability by its corresponding exit probability prevents a rarely reached exit from having disproportionate influence on $R_e$.

\subsubsection{Within-layout correction}
We center the kernel $K_d(1+K_b)/2$ within geometry cells and regress $Y_i(e)-\bar Y_{\gamma_i,e}$ to estimate $F_e$. Combining the geometry prior, the completion estimate, and this correction gives
\begin{equation}
 \begin{aligned}
 U_e&=G_e+\alpha(R_e-G_e)+\beta F_e,\\
 e^*&=\arg\max_{e\in\{N,S\}}U_e .
 \end{aligned}\label{eq:policy}
\end{equation}
Ties favor Native. The score $U_e$ ranks experts. Only $R_e$ has the interpretation of a completion probability under the fitted outcome model.
\section{Experiments}\label{sec:experiments}
We use matched simulation trials to separate the effects of changing the motion family from those of changing the selection rule. On the physical G1, we evaluate online swing selection and measure how the foot responds to each motion coordinate.

\subsection{Experimental Setup and Evaluation Criteria}\label{sec:setup}
\subsubsection{Platform and training}

We evaluate a Unitree G1 in Isaac Lab with Isaac Sim 4.5.0 on a server with four NVIDIA RTX 4090 GPUs. We simulate dynamics at 200~Hz and update control and depth observations at 50~Hz. From each $64\times36$ depth image we retain the central 32 columns of the lower 18 rows, apply a $3\times3$ Gaussian filter ($\sigma=1$ pixel), clip to $[0,2.5]$~m, and normalize to $[0,1]$. Eight depth samples spaced five ticks apart span 0.70~s. We initialize the history by repeating the first frame and allow the latest observation to lag by one or two ticks. Body history spans eight consecutive ticks.

Depth encoders use a four-channel $3\times3$ convolution, max pooling, and two 256-unit layers. Actor and critic widths are 256, 128, and 64 with ELU activations. The AMP discriminator~\cite{amp} uses ten-frame clips at 50~Hz, hidden widths of 1,024 and 512 with ReLU activations, and reward weight 0.25.

Each proximal policy optimization update~\cite{ppo} uses 24 transitions per environment across 2,048 environments and three epochs of four minibatches. The AdamW learning rate is $3\times10^{-5}$, discount 0.99, generalized advantage parameter 0.95, and clipping ratio 0.2.

\subsubsection{Terrain geometry}
Four layouts vary direction and support area. Tread $S_1$ spans $x=0.65$--$1.12$~m. Ascent A and Descent A have continuous treads 3~m wide. Ascent B has gaps of 0.12, 0.15, and 0.11~m before $S_2$, $S_3$, and $S_4$. At nominal geometry, $S_2$ and $S_3$ measure $0.31\times0.42$ and $0.35\times0.38$~m, centered 0.08~m on opposite sides of the midline. Descent B has full-width treads with gaps of 0.12 and 0.14~m before $S_2$ and $S_3$.

We shift the end of $S_2$ and start of $S_3$ together by $\delta\in\{-4,-2,0,2,4\}$~cm and adjust their heights by $+\delta/2$ and $-\delta/2$. This preserves the gap and yields 20 geometry cells.

\begin{figure*}[!t]
\centering
\includegraphics[width=.90\linewidth]{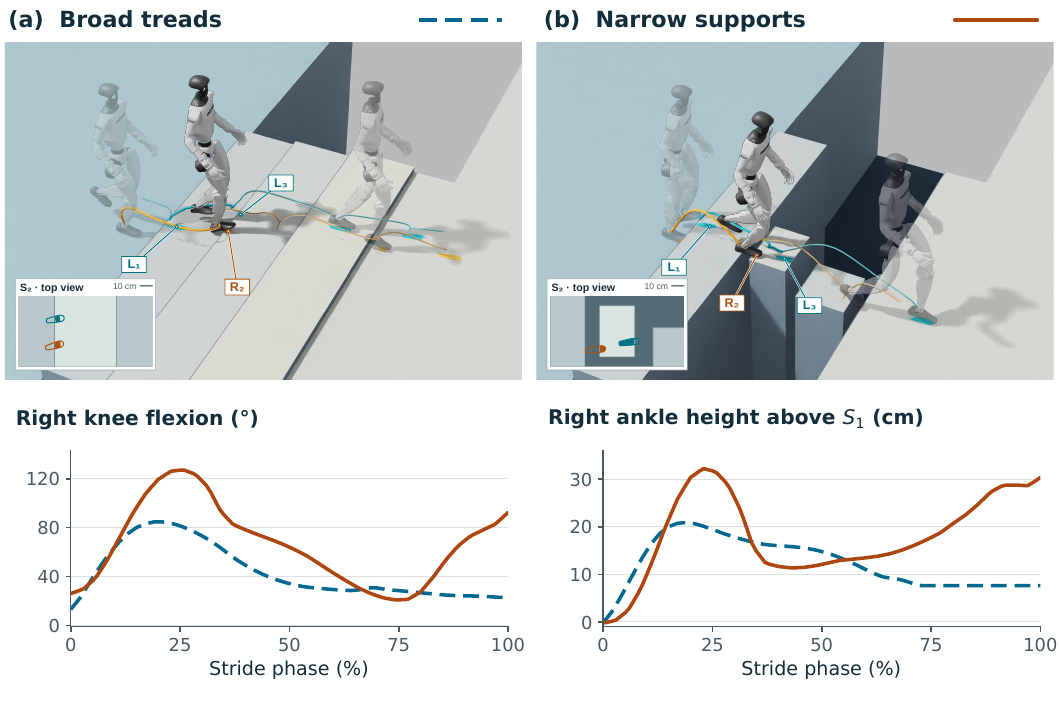}
\caption{Strides with the same left--right--left loading order. The dashed trace shows (a) Native AMP on broad treads and the solid trace shows (b) Specialist AMP on narrow supports. We align successive left touchdowns and measure ankle heights relative to the first tread. Both controller and terrain differ across panels.}
\label{fig:3}
\end{figure*}

\subsubsection{Support and route completion}
We register a support event only when the vertical load on a foot reaches at least 30~N. At least 95\% of its 49 sole points must have known terrain height, and at least 30\% must lie on the designated surface with both sole-to-terrain and terrain-to-tread errors within 2.5~cm. Six consecutive qualifying samples at 50~Hz on one foot and surface define support.

Exit requires both feet to have registered a sample on the exit surface and at least one foot to remain loaded there. All sole points must reach $x\geq2.50$~m and the root $x\geq2.85$~m with tilt at most 0.5~rad. Eleven consecutive qualifying samples confirm exit. Survival requires staying within $-0.40\le x\le3.98$~m and $|y|\le1.15$~m without termination until $T=12$~s from reset. Intermediate supports serve as diagnostics.

Let $E_i$ indicate exit and $B_i$ survival. For $n_E=\sum_i E_i>0$ exits and $n_Y=\sum_i E_i B_i$ successes, the exit rate (ER), post-exit failure rate (PFR), and route success rate (SR) satisfy
\begin{equation}
 \mathrm{ER}=\frac{n_E}{n},\quad
 \mathrm{PFR}=1-\frac{n_Y}{n_E},\quad
 \mathrm{SR}=\mathrm{ER}(1-\mathrm{PFR}).
 \label{eq:rates}
\end{equation}
For a rule $p$ choosing from a pair, let $\mathcal D=\{i:Y_i(a)\ne Y_i(b)\}$. Selection accuracy $\mathrm{SA}=1-M_p/|\mathcal D|$ measures correct choices on states where exactly one candidate succeeds.
\subsection{Swing Structure and Coordinate Transfer}\label{sec:results}
The 11.3~cm difference in peak ankle height in Fig.~\ref{fig:3} reflects a change in both terrain and expert. To isolate the effect of amplitude, we hold the starting state, terrain, and controllers fixed within each sweep.

\subsubsection{Feasibility and swing order}
At 80 starts we sweep $z=i/8$ for $i=0,\ldots,8$, repeating $0,0.5,1$. We compare nominal onset with half the predicted delay, clipped to $[0,20]$ ticks before halving and rounded afterward. Right-foot-first scores below 0.52 yield zero delay.

Under each schedule, $z_s$ and $z_\ell$ both succeed at 72 of 80 starts. The midpoint fails at one of these starts under nominal timing and four under half delay (Table~\ref{tab:cohort}). On Ascent B at $+4$~cm, both midpoint executions fail at 3.62~s despite the same early foot order as the two successful swings. This failed intermediate execution separates the successful amplitudes into distinct components of the scalar feasible set at this start.

All 12 executions succeed at 63 starts under nominal timing and 61 under half delay. Requiring a registered swing with the same foot and loading order through $S_1$ leaves 36 and 34 starts, respectively. The eligibility criteria in Table~\ref{tab:cohort} are independent of the shape of the registered trajectory.

We sample 51 phases from liftoff to touchdown. Among the 24 possible assignments, matching trajectories in coordinate order uniquely minimizes the error over 12 leg angles at 35/36 and 33/34 starts (Table~\ref{tab:channel}). Excluding the three joints receiving the pulse gives 33/36 and 32/34. For sole-center displacement, the counts are 30/36 and 27/34.

\subsubsection{Interpolation accuracy}
Interpolation yields lower error than the optimal two-template fit at 20/36 and 24/34 starts for the legs, 24/36 and 14/34 for the foot, and 16/36 and 8/34 for both. Among 17 matched starts with positive delay, interpolation improves the foot prediction at ten starts under nominal timing and four under half delay (Table~\ref{tab:paired}). The timing dependence is stronger for foot position than for joint order. In particular, the twelve-joint ordering remains correct at all matched starts under both schedules.

\subsubsection{Coordinate retrieval after transfer}
\begin{table}[!htbp]
\centering\BTRtabspace
\caption{Motion Coordinate Retrieval and Route Completion Under Scheduled Expert Handoff}
\label{tab:3}
\setlength{\tabcolsep}{1.2pt}
\begin{tabular*}{\linewidth}{@{\extracolsep{\fill}}lrrrrr@{}}
\toprule
& &\multicolumn{3}{c}{Retrieval Accuracy (\%)$\uparrow$}& SR\\
\cmidrule(lr){3-5}
Training Target & Queries & @35\% & @50\% & Full stride & (\%)$\uparrow$\\
\midrule
Coordinate-Averaged Target & 320 & 51.56 & 46.25 & 50.31 & 86.88\\
\textbf{Coordinate-Specific Target (Ours)} & 320 & \textbf{96.25} & \textbf{95.00} & \textbf{97.50} & \textbf{92.50}\\
\bottomrule
\end{tabular*}
\end{table}
For transfer, we fit 245 residual sequences at 49 of the 80 starts using $z=0,0.25,0.5,0.75,1$. The interleaved coordinates $z\in\{1,3,5,7\}/8$ provide 196 held-out sequences. We test both $z_s$ and $z_\ell$ at 40 new starts per layout, giving 320 queries at 160 starts. The Coordinate-Averaged Target replaces each start's residuals by their mean, retaining the coordinates and decoder.

Retrieval accuracy (RA) is the fraction of queries whose executed stride is closer to the requested teacher stride than to the alternative in root-mean-square error over 12 leg angles. We sample 101 phases between successive left touchdowns, testing at 35\% and 50\% and over the entire stride. Failed routes remain in the denominator.

Reconstruction error on the 196 withheld residual sequences is below $2\times10^{-7}$ action units. For a linear teacher $D(z)=zW_0$, averaging reduces the fitted gain by one third on the training grid, since $W_{\rm avg}=(\bar z^2/\overline{z^2})W_0=2W_0/3$.

The marginal counts in Table~\ref{tab:3} also bound the number of starts at which both queries retrieve the intended stride and complete the route. With coordinate-specific supervision, eight full-stride retrieval errors and 24 route failures affect at most 32 of 160 starts. At least 128 starts therefore satisfy both criteria for both queries. Averaging yields only 161 full-stride matches, enough for at most 80 such starts.
\subsection{Swing Selection Under Body-State Interventions}\label{sec:swinglookup}
\begin{table}[!t]
\renewcommand{\thetable}{\Roman{table}-A}
\centering\BTRtabspace
\caption{Swing Residual Amplitude Selection Under Body-State Interventions}
\label{tab:matched}
\setlength{\tabcolsep}{1.0pt}
\begin{tabular*}{\linewidth}{@{\extracolsep{\fill}}lrrrr@{}}
\toprule
Method & SR (\%)$\uparrow$ & Correct$\uparrow$ & SA (\%)$\uparrow$ & PRA (\%)$\uparrow$\\
\midrule
FSR ($z{=}0.375$) & 95.00 & 85 & 58.62 & --\\
FSR ($z{=}0.625$) & 93.61 & 60 & 41.38 & --\\
Depth-History Only & 95.39 & 92 & 63.45 & 62.58\\
Cyclic Body-State Permutation & 95.67 & 97 & 66.90 & 50.32\\
Without Pairwise Supervision & 95.67 & 97 & 66.90 & 65.16\\
\midrule
\begin{tabular}[c]{@{}l@{}}\textbf{State-Conditioned Amplitude}\\\textbf{Selection (Ours)}\end{tabular} & \textbf{97.33} & \textbf{127} & \textbf{87.59} & \textbf{83.87}\\
\bottomrule
\end{tabular*}\par\smallskip
\begin{minipage}{\linewidth}\footnotesize\raggedright
Paired lookup on 1,800 states. Correct and SA use 145 states with one successful amplitude. PRA uses 155 comparisons with unequal gains. Dashes denote fixed rules without a ranking score.
\end{minipage}
\end{table}
\subsubsection{Paired interventions}
After tick 25, we change one robot's forward velocity by $\pm0.12$~m/s, lateral velocity by $\pm0.09$~m/s, or pitch rate by $\pm0.16$~rad/s. Terrain, commands, and the other 19 simulation assignments remain fixed. Each of 600 starts yields negative, neutral, and positive conditions. We execute both swings under each condition. In paired lookup, a rule uses the recorded predecision history to select a swing and receives that swing's recorded outcome. This protocol permits a comparison of selection rules on identical starts. We report fresh closed-loop executions separately.

We train 256 trees on 5,520 states from 324 seeds. Each tree uses depth 11, at least 12 states per leaf, and 16 features per split. A ridge selector tests reversals in two diagnostic cohorts of 120 starts each (Appendix~\ref{app:selection}).

\begin{figure*}[!t]\centering
\includegraphics[width=.90\linewidth]{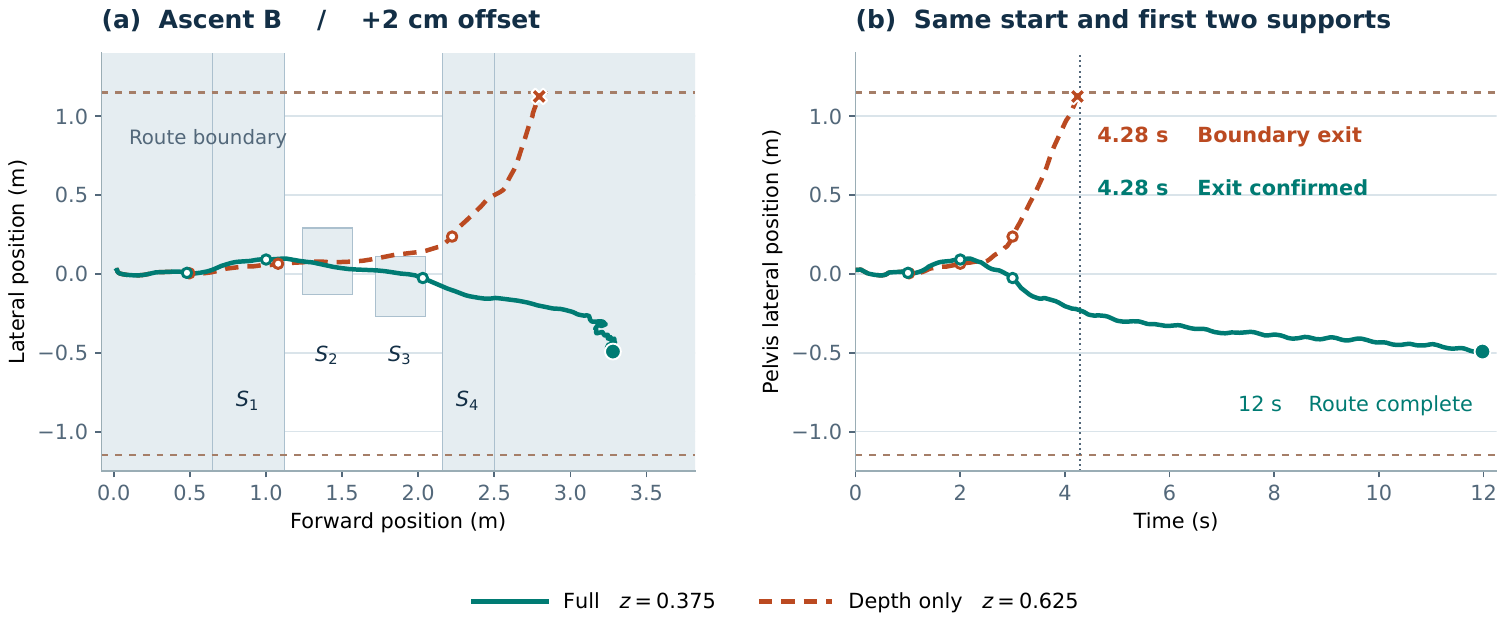}\\[5pt]
\includegraphics[width=.96\linewidth]{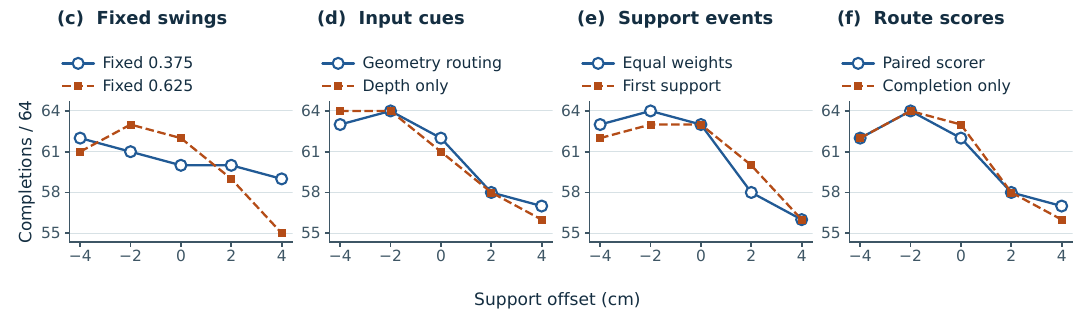}
\caption{Early support and subsequent stability. (a)--(b) Schematic trajectories on Ascent B diverge after two common supports. The velocity intervention is a separate trial. (c)--(f) Closed-loop completions for eight rules on 64 starts per offset. Fixed curves denote FSR. Equal counts overlap.}
\label{fig:4}
\end{figure*}

\subsubsection{Comparisons and ranking}
Fixed Swing Residuals (FSR) use $z=0.375$ or $0.625$ with the same decoder, controllers, and handoff schedule as the online selector. Depth-History Only refits the selector without proprioception. Cyclic Body-State Permutation rotates body histories across interventions at the same start. We also train a selector without pairwise outcome supervision. Depth, commands, and feedback control remain unchanged.

Pairwise ranking accuracy (PRA) compares intervention $i$ to its neutral state $j$ for $g_i\ne g_j$. For scores $v$ favoring $z_s$, it measures the fraction with $(v_i-v_j)(g_i-g_j)>0$~\cite{burges}. Ties count as errors. PRA includes changes between a tie and a unique success.

\subsubsection{Reversals on unchanged terrain}
The set of successful swings varies with the approach at 25/120 and 23/120 starts in the two diagnostic cohorts. At two and three starts, respectively, the only successful choice reverses. Each reversal gives an empty intersection in Proposition~\ref{prop:routing}, even if the routing rule has access to the exact terrain geometry.

On Ascent B, only $z_\ell$ succeeds at the original velocity. Reducing forward velocity by 0.12~m/s leaves only $z_s$ viable. The diagnostic selector switches to $z_s$ and confirms exit at 4.60~s. Depth-History Only retains $z_\ell$ and fails from excessive tilt at 5.36~s despite loading the same first two supports. Both rules miss a reversal after a $-0.16$~rad/s pitch-rate change at another start.

\subsubsection{Paired selection and closed-loop execution}
In Table~\ref{tab:matched}, both swings succeed in 1,625 states and both fail in 30. Only $z_s$ succeeds in 85 states and only $z_\ell$ in 60. The selector chooses the successful swing in 127 of these 145 states, yielding 1,752 completions by paired lookup.

Only 18 of the 48 failures admit a successful alternative within the pair. The selector gains 42 completions over the better fixed swing, recovering 70\% of the gap to the best choice at every state. Pairwise supervision raises correct rankings from 101 to 130 of 155.

The swings in Fig.~\ref{fig:4}(a)--(b) diverge after two supports. In the closed-loop comparison, both fixed swings load $S_1,S_2$ at 194/320 starts. Only one completes the route at nine of those starts. The eight rules in Fig.~\ref{fig:4}(c)--(f) complete 300--304 routes. The paired score yields 303 completions online and 304 by lookup, with seven disagreements (Appendix~\ref{app:selection}).

These comparisons hold the available swings fixed. In states where both swings fail, the remaining question is whether a different motion can restore feasibility.
\subsection{Feasibility Recovery Through Lateral Placement}\label{sec:recovery}
\begin{table}[!htbp]\centering\BTRtabspace
\addtocounter{table}{-1}
\renewcommand{\thetable}{\Roman{table}-B}
\def\theHtable{\arabic{table}.B}
\caption{Feasibility Recovery Across Motion Candidate Sets}
\label{tab:recovery}
\setlength{\tabcolsep}{0.9pt}
\begin{tabular*}{\linewidth}{@{\extracolsep{\fill}}lccrrrr@{}}
\toprule
& & & Feasible & Coverage & Recovered & FRR\\
Candidate set & Dim. & $|\mathcal Z|$ & states$\uparrow$ & (\%)$\uparrow$ & states$\uparrow$ & (\%)$\uparrow$\\
\midrule
Fixed $0.375$ & 1 & 1 & 828/900 & 92.00 & -- & --\\
Fixed $0.625$ & 1 & 1 & 842/900 & 93.56 & -- & --\\
Original candidate pair & 1 & 2 & 874/900 & 97.11 & -- & --\\
\midrule
Midpoint interpolation & 1 & 3 & 880/900 & 97.78 & 6/26 & 23.08\\
Lower amplitude & 1 & 3 & 882/900 & 98.00 & 8/26 & 30.77\\
Higher amplitude & 1 & 3 & 888/900 & 98.67 & 14/26 & 53.85\\
Symmetric expansion & 1 & 4 & 890/900 & 98.89 & 16/26 & 61.54\\
Original five & 1 & 5 & 891/900 & 99.00 & 17/26 & 65.38\\
Optimized five & 1 & 5 & 893/900 & 99.22 & 19/26 & 73.08\\
\midrule
1-D motion family & 1 & 6 & 894/900 & 99.33 & 20/26 & 76.92\\
Dense 1-D sampling & 1 & 8 & 894/900 & 99.33 & 20/26 & 76.92\\
\midrule
\begin{tabular}[c]{@{}l@{}}\textbf{Two-Dimensional}\\\textbf{Motion Family (Ours)}\end{tabular} & \textbf{2} & \textbf{8} & \textbf{897/900} & \textbf{99.67} & \textbf{23/26} & \textbf{88.46}\\
\bottomrule
\end{tabular*}\par\smallskip
\begin{minipage}{\linewidth}\footnotesize\raggedright
Dim. counts input coordinates and $|\mathcal Z|$ counts candidates. FRR uses the 26 states missed by the pair. Subsets of the pair cannot recover these states (--).
\end{minipage}
\end{table}
We compare candidate sets on a separate cohort of 900 matched states (Table~\ref{tab:recovery}). Coverage is $|\mathcal C(\mathcal Z)|/n$. The original pair covers 874 states. The feasibility recovery rate (FRR) is the fraction of the remaining 26 states in which any candidate succeeds.

Adding the midpoint recovers six states. Adding a lower or higher amplitude recovers eight or 14, respectively. Six amplitudes cover 894 states. Adding $0.125$ and $1.000$ leaves the same six states uncovered. Replacing these outer amplitudes with $\pm4$~cm lateral offsets at $z_{\rm sw}=0.625$ recovers three of the six. At equal budget, coverage increases by 0.33 percentage points (3/900) and FRR by 11.54 points (3/26).

The shared amplitudes already cover all 894 states reached by dense scalar sampling (Appendix~\ref{app:coverage}). The gain thus measures the benefit of changing the correction direction at the tested resolution. Other amplitudes between samples may also yield feasible motions.

In three of the six states missed by dense sampling, every tested amplitude leads to a lateral boundary crossing. The number coincides with the recovery count, but the aggregate data do not identify which states the lateral requests recover.

Of the original 26 failures, 22 exhibit distinct swing and lateral responses under~\eqref{eq:screen} (Table~\ref{tab:response}-B). The center coordinate fails by construction on this subset. The response test measures foot motion through touchdown. A later loss of balance can still prevent route completion.

Equation~\eqref{eq:miss} quantifies the gap between coverage and online performance. To exceed the dense scalar set's maximum of 894 completions, a selector operating on the expanded set can miss at most two of its 897 covered states.
\subsection{Expert Selection and Post-Exit Stability}\label{sec:primary}
\begin{table}[!t]\centering\BTRtabspace
\caption{Expert Selection and Post-Exit Stability}
\label{tab:expert}
\setlength{\tabcolsep}{1pt}
\begin{tabular*}{\linewidth}{@{\extracolsep{\fill}}lrrrr@{}}
\toprule
Method & SR (\%)$\uparrow$ & SA (\%)$\uparrow$ & ER (\%)$\uparrow$ & PFR (\%)$\downarrow$\\
\midrule
Layout-Conditioned Native & 77.24 & 54.19 & 87.19 & 11.41\\
Layout-Conditioned Specialist & 75.26 & 48.60 & 93.85 & 19.81\\
Predicted Layout Routing & 79.06 & 59.32 & 93.80 & 15.71\\
Privileged Geometry Routing & 82.60 & 69.31 & 93.49 & 11.64\\
T-Learner & 82.97 & 70.34 & 92.81 & 10.61\\
\midrule
Fused Exit Score & 83.28 & 71.22 & 94.06 & 11.46\\
Fused Completion Score & 84.11 & 73.57 & 93.33 & 9.88\\
Depth-History Only & 84.17 & 73.72 & 93.59 & 10.07\\
Matched Body-State Permutation & 83.13 & 70.78 & 93.18 & 10.79\\
\midrule
\begin{tabular}[c]{@{}l@{}}\textbf{Continuation-Aware Expert}\\\textbf{Selection (Ours)}\end{tabular} & \textbf{85.78} & \textbf{78.27} & \textbf{94.90} & \textbf{9.60}\\
\bottomrule
\end{tabular*}\par\smallskip
\begin{minipage}{\linewidth}\footnotesize\raggedright
Paired evaluation on 1,920 starts. SA refers to the 681 starts with one successful candidate. Both layout-conditioned baselines share $\pi_B$ on Ascent B. Their SA entries report success on the same subset.
\end{minipage}
\end{table}
\subsubsection{Model selection}
We split 3,200 development starts by seed for four-fold validation. For each of seven rules, we subtract one seed-level standard error from the mean gain over geometry routing. Maximizing this criterion gives $\alpha=0.50$ and $\beta=0.25$ in~\eqref{eq:policy}. Ridge penalties are 0.025 for geometry, 0.012 for state, and 4.0 for history. Logistic fits use $C=0.18$, tolerance $10^{-7}$, and at most 300 iterations. We refit on 80 development seeds and freeze the rule for lookup on 1,920 paired starts. All rules use the same recorded expert outcomes.

\subsubsection{Comparison methods}
We supply the true layout to Layout-Conditioned Native and Layout-Conditioned Specialist before rollout. Both assign the enhanced policy $\pi_B$ with $z=0.625$ to Ascent B and retain their respective base expert elsewhere. Thus these controls permit a layout-specific intervention while keeping the choice independent of the approach state.

Following the principle of terrain routing~\cite{dog,ly}, Predicted Layout Routing uses the best development expert for the layout inferred from depth. Privileged Geometry Routing selects the better expert over 160 development starts per true layout and offset. Ties favor Native. The T-Learner~\cite{kunzel} fits one completion regressor per expert with the centered depth and body kernel and ridge penalty four. It selects the expert with the higher estimate.

In~\eqref{eq:policy}, Fused Exit Score replaces $R_e$ by $q_e$. Fused Completion Score uses a logistic estimate of final success. Both retain the geometry and history terms.

\subsubsection{Exit and completion}
In Table~\ref{tab:expert}, Layout-Conditioned Specialist reaches 1,802 exits versus 1,674 for Layout-Conditioned Native. It also incurs 357 post-exit failures versus 191. The specialist therefore reaches 128 more exits but completes 38 fewer routes.

In the paired expert study, both candidates succeed at 1,114 starts and fail at 125. Of the 681 starts at which the experts differ in outcome, predicted layout selects correctly at 404, known geometry at 472, and our rule at 533. Conditioning on the approach resolves 61 more cases than a fixed expert per true geometry cell, a gain of 8.96 percentage points on decisive starts and 3.18 overall.

With the expert pair held fixed, the failure count separates according to~\eqref{eq:miss}. Of the 273 unsuccessful routes under our rule, 125 lack a successful expert and 148 result from choosing the failing expert. An improved selector can address the latter group. The former requires a change in the available policies or in the approach that precedes the decision.

Of 1,822 exits under our rule, 175 end in failure. Relative to Fused Exit Score, 16 more exits and 32 fewer post-exit failures account for 48 additional completions. Fused Completion Score uses the full horizon but completes 32 fewer routes than our rule.

\begin{figure*}[!t]
\noindent\begin{minipage}{\textwidth}\BTRsetfigurecaption
\centering
\begin{minipage}{.775\linewidth}
\centering\includegraphics[width=\linewidth]{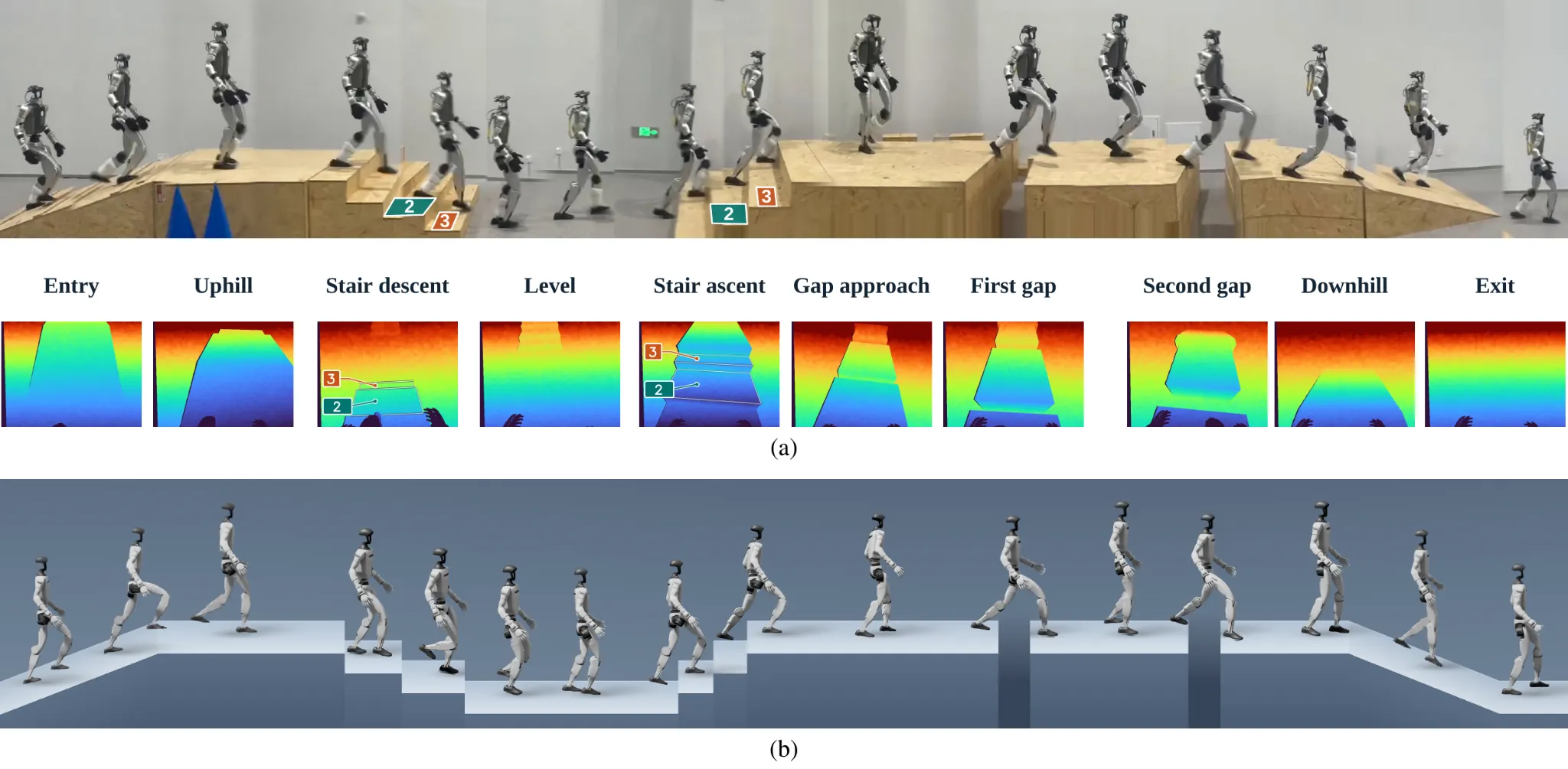}\par
\end{minipage}\par
\caption{G1 traversal of a mixed-terrain course. (a) On both staircases, tread 2 (teal) is longer than tread 3 (orange) along the direction of travel. Schematic markers indicate tread length. Depth views are grouped by terrain stage. (b) Simulated traversal in the same obstacle order.}
\label{fig:5}
\end{minipage}\par
\par\vspace{10pt}
\noindent\begin{minipage}{\textwidth}\BTRsetfigurecaption
\centering
\includegraphics[width=.66\linewidth]{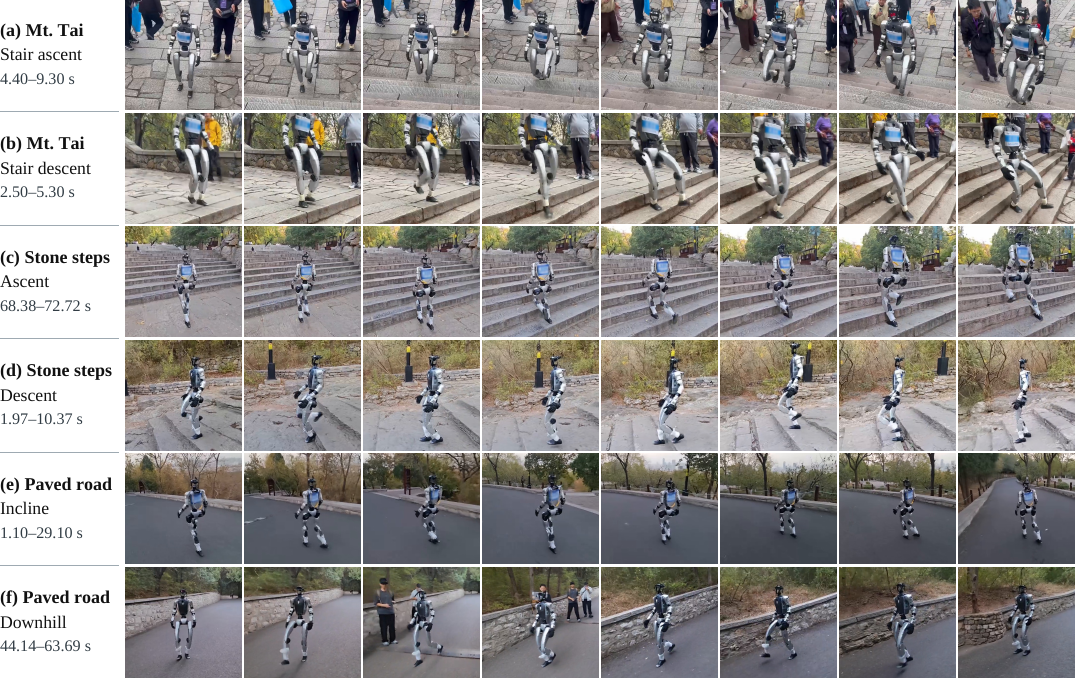}
\caption{Field deployment with online swing residual selection and a scheduled Native-to-Specialist handoff. Paired rows show ascent and descent on (a)--(b) Mt.~Tai stairs, (c)--(d) stone steps on a mountain trail, and (e)--(f) paved slopes. Each row follows one recording from left to right.}
\label{fig:mountain}
\end{minipage}\par
\end{figure*}

\subsection{Robustness to Partial Depth Observations}\label{sec:sensor}
We assess the contribution of body history by removing it from the expert selector or exchanging it across trials matched by layout, offset, world, and slot. Removing body history costs 31 completions and permuting it costs 51 (Table~\ref{tab:expert}).

To simulate partial visibility, we replace the bottom six rows of each depth frame with copies of the row immediately above them. We rescore the histories with the recorded expert outcomes held fixed. The drop in success rate is $\Delta\mathrm{SR}_{\rm mask}=\mathrm{SR}_{\rm intact}-\mathrm{SR}_{\rm masked}$ in percentage points.

On Descent B, masking near-field depth costs 58/480 successes with depth alone and 18/480 with fusion (Table~\ref{tab:abl}). Fusion reduces the drop in success rate by 8.33 percentage points on Descent B and 2.29 on Ascent A. The larger reduction on Descent B indicates that body history is particularly useful for selecting an expert when nearby descending treads are obscured. The mask affects only the observations used for selection. This comparison leaves the feedback policies and their inputs unchanged.
\par\medskip
\noindent\begin{minipage}{\linewidth}\BTRsettablecaption\centering\BTRtabspace
\caption{Robustness to Partial Depth Observations}
\label{tab:abl}
\setlength{\tabcolsep}{1pt}
\begin{tabular*}{\linewidth}{@{\extracolsep{\fill}}llrrr@{}}
\toprule
Terrain & Method & Intact SR$\uparrow$ & Masked SR$\uparrow$ & SR Drop$\downarrow$\\
\midrule
Ascent A & Depth-History Only & 95.42 & 88.75 & 6.67\\
& \begin{tabular}[c]{@{}l@{}}\textbf{Depth--Proprioception}\\\textbf{Fusion (Ours)}\end{tabular} & \textbf{95.63} & \textbf{91.25} & \textbf{4.38}\\
\midrule
Descent B & Depth-History Only & 75.00 & 62.92 & 12.08\\
& \begin{tabular}[c]{@{}l@{}}\textbf{Depth--Proprioception}\\\textbf{Fusion (Ours)}\end{tabular} & \textbf{76.25} & \textbf{72.50} & \textbf{3.75}\\
\bottomrule
\end{tabular*}\par\smallskip
\begin{minipage}{\linewidth}\footnotesize\raggedright
Offline lookup on 480 starts per terrain. SR is in percent. Drops are percentage points computed from unrounded rates.
\end{minipage}
\end{minipage}\par
\subsection{Real-World Experiments}\label{sec:hw}
\subsubsection{Onboard sensing and execution}
The Unitree G1 uses a head-mounted depth camera and 29 joint channels. We resize $640\times480$ frames to $480\times270$, repair near-field dropouts, and construct the $8\times18\times32$ input. The 30-Hz camera supplied 29.9 frames/s over five segments. The 50-Hz controller holds the latest frame between updates and samples every fifth tick for a 0.70~s history. During the Native approach, the selector chooses $z=0.375$ or $0.625$ from depth and body history. Specialist takes over on schedule.

\subsubsection{Controlled traversals}
Each controller ran three trials per speed (Table~\ref{tab:hardware}). At the lower speed, the smaller amplitude completed one more trial than the larger amplitude. At the higher speed, the larger amplitude completed two more. The online selector completed all six trials under the same handoff schedule. These counts describe performance at the tested approach speeds.
\par\medskip
\noindent\begin{minipage}{\linewidth}\BTRsettablecaption\centering\BTRtabspace
\caption{Controlled G1 Traversals Under Scheduled Expert Handoff}
\label{tab:hardware}
\setlength{\tabcolsep}{0pt}
\begin{tabular*}{\linewidth}{@{\extracolsep{\fill}}lcccrr@{}}
\toprule
 & Online & Lower & Higher & & SR\\
Controller & Choice & Speed & Speed & Total & (\%)$\uparrow$\\
\midrule
Fixed $z{=}0.375$ & Off & 3/3 & 1/3 & 4/6 & 66.67\\
Fixed $z{=}0.625$ & Off & 2/3 & 3/3 & 5/6 & 83.33\\
\textbf{Swing Selector (Ours)} & \textbf{On} & \textbf{3/3} & \textbf{3/3} & \textbf{6/6} & \textbf{100.00}\\
\bottomrule
\end{tabular*}
\end{minipage}\par
\par\smallskip

\subsubsection{Foot response to lateral adjustment}
A separate G1 experiment measured foot motion at 20 independent starts (Table~\ref{tab:response}-C). Across the 20 response matrices, the median second singular value was 18.72~mm, the median singular-value ratio was 0.617, and the median angle was $77.83^\circ$. The observed ranges satisfy~\eqref{eq:screen}. Thus the measured lateral response retains a component transverse to the swing response despite coupling between clearance and placement.

\subsubsection{Mixed terrain and mountain paths}
Figure~\ref{fig:5} follows the G1 from a ramp through stair descent, level ground, stair ascent, gaps, and a downhill exit. Figure~\ref{fig:mountain} shows ascent and descent on Mt.~Tai stairs, stone steps on a mountain trail, and paved slopes. These field recordings are separate from the 18 controlled trials.
\section{Conclusion and Limitations}\label{sec:conclusion}
We proposed a framework for all-terrain humanoid locomotion based on conditional feasible motion families. Our method preserves distinct swings during policy transfer and uses depth and body histories to predict stability across successive supports. In simulation, selecting motions according to the approach state improved route completion, and lateral adjustments recovered routes on which every tested swing amplitude failed. We deployed the controller on a Unitree G1 for outdoor ascent and descent on Mount Tai stairways, irregular stone steps, and paved slopes. Online adaptation in the field was limited to swing amplitude under scheduled expert handoff. We evaluated lateral placement separately in controlled hardware trials. Jointly selecting swing amplitude and lateral placement online could help the robot maintain support on narrow, offset steps.
\IEEEtriggeratref{17}

\clearpage
\setcounter{section}{0}
\setcounter{equation}{0}
\setcounter{table}{0}
\renewcommand{\thesection}{S.\Roman{section}}
\renewcommand{\thesectiondis}{\thesection.}
\renewcommand{\theequation}{S\arabic{equation}}
\renewcommand{\thetable}{S\Roman{table}}
\def\theHsection{app.\arabic{section}}
\def\theHsubsection{\theHsection.\arabic{subsection}}
\def\theHsubsubsection{\theHsubsection.\arabic{subsubsection}}
\def\theHequation{app.\arabic{equation}}
\def\theHtable{app.\arabic{table}}
\twocolumn[{\centering\Large Appendix. Motion Analysis and Evaluation Protocols\par\vspace{1.5\baselineskip}}]
\section{Viability and Resolution}\label{app:viability}
Two scales govern sampling. One describes how far a coordinate can change while preserving route success. The other describes how finely a controller must sample that interval to reproduce a particular stride.

\subsection{From the Route Criterion to a Local Interval}
At a fixed approach, each strictly satisfied route constraint has positive slack. Examples include distance beyond the exit and remaining lateral room. Dividing each slack by a positive reference scale puts the constraints in common units.

Let $e_t(z)$ be the minimum slack of a sufficient set of exit tests at tick $t$, including the required contact conditions. Let $b_t(z)$ similarly enforce the survival and nontermination tests. With eleven consecutive samples required for exit, sufficient margins are
\begin{align}
 m_E(z)&=\max_{0\le t\le K-10}\min_{0\le j\le10}e_{t+j}(z),\\
 m_B(z)&=\min_{0\le t\le K}b_t(z),
\end{align}
where $K$ denotes the last tick. The contact flags remain fixed on the branch under consideration.

Finite minima and maxima preserve a common Lipschitz bound. Let $L_k$ be such a bound for $m_k$ on the branch. If the center $z_0$ has positive margins, every coordinate at distance less than
\begin{equation}
 r_v=\min\left\{d(z_0,U_\sigma^c),\
             \min_{k:L_k>0}m_k(z_0)/L_k\right\}\label{eq:app-viable}
\end{equation}
is viable, with an empty minimum interpreted as infinity. This sufficient radius depends on the margins, their Lipschitz constants, and the distance to a branch boundary. Binary outcomes alone do not determine it.

\subsection{Sampling Resolution}
On the interval of Proposition~\ref{prop:chart}, integration of the derivative and projection onto $v/\|v\|$ give
\begin{equation}
 (1-\eta)s|u-w|\le\|\Psi(u)-\Psi(w)\|
 \le(1+\eta)s|u-w| .
\end{equation}
With both endpoints sampled, grid spacing $a$ gives nearest-sample error at most $(1+\eta)sa/2$. For an error tolerance $\epsilon>0$, spacing $a\le2\epsilon/[(1+\eta)s]$ suffices.
\newpage

\section{Finite Tests and Error Bounds}\label{app:bounds}
\subsection{Stored Residuals and Fitted Templates}
Storing $z_s W$ and $z_\ell W$ exactly reproduces the decoder at the deployed scales. Given identical disturbances, feedback, and selection, equality of actions follows by induction from the same initial state.

The two templates in the trajectory test have a different role. At a single start and for one channel group, they approximate \emph{four} measured swings. The fit uses all four targets and allows arbitrary centroids, including those outside the reachable set. For any nonempty cluster $C$ of target indices, the minimum sum of squared errors is
\begin{equation}
 \min_p\sum_{i\in C}\|X_i-p\|^2
 =\frac{1}{|C|}\sum_{\substack{i<j\\i,j\in C}}\|X_i-X_j\|^2 .
\end{equation}
It is attained at the mean. We fix the final index in one cluster and enumerate the seven nonempty choices of a second cluster. A single centroid cannot improve this optimum. The square root of one quarter of the minimum total gives $E_2$.

\subsection{Sensitivity of the Order Test}
Write $P_j=(X_{j-1}+X_{j+1})/2$ for odd $j$ in $J=\{1,3,5,7\}$. For a permutation $\pi$ of $J$, define
\begin{align}
 D_\pi&=\left(\tfrac14\sum_{j\in J}\|P_j-X_{\pi(j)}\|^2\right)^{1/2},\\
 \rho_{\rm ord}&=\tfrac14\left[\min_{\pi\ne{\rm id}} D_\pi-D_{\rm id}\right]_+ .
\end{align}
The identity error $D_{\rm id}$ is $E_I$. A positive $\rho_{\rm ord}$ implies four distinct targets. If every registered trajectory changes by at most $\epsilon$ in trajectory norm, each midpoint moves by at most $\epsilon$. The reverse triangle inequality bounds each change in $D_\pi$ by $2\epsilon$. The best incorrect assignment can therefore close the gap by at most $4\epsilon$. The true order remains uniquely optimal whenever $\epsilon<\rho_{\rm ord}$.

Likewise, the distance to the set of arrays with at most two distinct values changes by at most $\epsilon$. The strict interpolation advantage survives for
\begin{equation}
 \epsilon<\rho_{\rm gap}=[E_2-E_I]_+/3 .
\end{equation}
These radii certify perturbations of registered trajectories on the same branch. They impose no bound on action noise or on changes of contact sequence.
\clearpage
\section{Registered Swing Data}\label{app:registration}
\subsection{Population and Selection}
Both timing schedules use the same 80 simulation starts, with 20 starts per seed and four seeds. At each start, the nine scales $z=i/8$ are augmented with repeats at $0,0.5,1$. Each schedule thus contains 960 executions. Histories through tick 32 agree within $10^{-6}$ at a matched start. The half-delay schedule includes zero shifts.

\begin{center}
\BTRsettablecaption\BTRtabspace
\caption{Eligibility and separate midpoint check}\label{tab:cohort}
\begin{tabular*}{\linewidth}{@{\extracolsep{\fill}}lrr@{}}
\toprule
Criterion & Nominal & Half delay\\
\midrule
Starts &80&80\\
All 12 routes complete &63&61\\
Also register the swing in all 12 &40&40\\
Also agree in foot and loading order &36&34\\
\midrule
Both deployed coordinates succeed &72&72\\
Of these, midpoint fails &1&4\\
\bottomrule
\end{tabular*}
\end{center}
Table~\ref{tab:cohort} applies the first four filters cumulatively. The last two rows independently test all 80 starts for a failed midpoint between two successful deployed scales. The four distinct failures include one shared by both schedules on Ascent B at $+4$~cm. The foot loading sequence through the first tread agrees across the three scales. The deployed scales confirm exit at 5.12 and 5.26~s under nominal timing. Both nominal midpoint executions fail the root-height test at 3.62~s.

\subsection{Registration and Units}
We inspect the first 130 ticks of the first episode. The first sustained landing on $S_1$ requires an identifiable foot that meets the support criteria. We exclude rolling contacts and ambiguous launches. We interpolate the 30-N force crossings, require at least 0.10~s of swing, and resample at 51 equally spaced phases. We match the sequence of loaded feet through $S_1$. Later contacts can differ.

The leg norm is the root mean square over phase and joint indices. For the nine-joint measure, we exclude right hip pitch, knee flexion, and ankle pitch before normalization. The foot norm is the root mean square of three-dimensional distances between sole centers in the environment frame. We retain absolute position.

\subsection{Joint and Foot Regularity}
A separate diagnostic required endpoint separation above both a fixed floor (0.01~rad or 0.01~m) and three times the maximum repeat discrepancy. It also required strictly decreasing maximum neighbor distance under successive grid refinement and lower mean midpoint error than the mean distance to the nearer neighbor. Both leg and foot met the criteria at 11/36 nominal and 8/34 half-delay starts. No Ascent B start met both. This diagnostic played no role in selecting the starts for the trajectory tests.

\newpage
\section{Trajectory Results}\label{app:results}
\subsection{Order, Approximation, and Sensitivity}
\begin{center}
\BTRsettablecaption\BTRtabspace
\caption{Registered trajectory tests by channel group}\label{tab:channel}
\begin{tabular*}{\linewidth}{@{\extracolsep{\fill}}lrrrrr@{}}
\toprule
Measurement & Order & $E_I<E_2$ & $E_I$ & $E_2$ & $\rho_{\rm ord}$\\
\midrule
\multicolumn{6}{@{}l}{\emph{Nominal timing, 36 starts}}\\
Leg, 12 joints &35&20&12.20&13.73&1.39\\
Leg, 9 joints &33&24&7.24&9.40&0.90\\
Foot center &30&24&10.84&11.60&0.68\\
\midrule
\multicolumn{6}{@{}l}{\emph{Half delay, 34 starts}}\\
Leg, 12 joints &33&24&11.47&14.03&1.90\\
Leg, 9 joints &32&25&7.66&9.89&1.22\\
Foot center &27&14&9.52&7.21&0.30\\
\bottomrule
\end{tabular*}\par\smallskip
\begin{minipage}{\linewidth}\footnotesize
Order counts starts where the identity assignment uniquely minimizes error among all 24 permutations. $E_I<E_2$ counts starts where interpolation beats the best two-centroid fit. The last three columns are medians in mrad for joints and mm for the foot. The order radius uses the same units as the corresponding trajectory error.
\end{minipage}
\end{center}

Under perturbations of at most 1~mrad per registered leg trajectory or 1~mm per foot trajectory, the order bound certifies 26/36 and 30/34 twelve-joint assignments, versus 14/36 and 11/34 for the foot. The approximation bound certifies a positive gap for 9/36 and 14/34 twelve-joint trajectories and 8/36 and 3/34 foot trajectories. These tolerances specify a sensitivity test in trajectory space.

\subsection{Matching Starts Across Schedules}
Of 43 distinct eligible starts, 27 qualify under both schedules. The half-delay schedule applies a positive shift at 17 of these. Table~\ref{tab:paired} compares these same 17 starts, avoiding differences in eligibility and excluding the ten with zero applied shift.

\begin{center}
\BTRsettablecaption\BTRtabspace
\caption{Interpolation wins on the 17 matched starts}\label{tab:paired}
\begin{tabular*}{\linewidth}{@{\extracolsep{\fill}}lrrrr@{}}
\toprule
Measurement & Nominal & Shifted & Gained & Lost\\
\midrule
Leg, 12 joints&12&14&4&2\\
Leg, 9 joints&13&15&3&1\\
Foot center&10&4&1&7\\
\bottomrule
\end{tabular*}
\end{center}
A gain denotes $E_I\ge E_2$ under nominal timing and $E_I<E_2$ under shifted timing. A loss denotes the reverse. The 12-joint order remains uniquely optimal at all 17 starts under both schedules. For the foot, the corresponding counts are 14 and 13.

\subsection{Scope of the Trajectory Tests}
The sweep conditions on route completion and matched loading order. The full-stride retrieval test in Table~\ref{tab:3} uses a separate transfer set and retains unsuccessful routes. This difference in eligibility prevents a direct comparison of their percentages.
\clearpage
\section{Selection and Evaluation Protocols}\label{app:selection}
\subsection{Separate Units of Analysis}
Table~\ref{tab:matched} evaluates which of the two deployed amplitudes the controller selects. Its 1,800 states come from three conditions at each of 600 starts. Table~\ref{tab:recovery} evaluates coverage on 900 states. A state is covered if any candidate completes the route. The two studies use the same reference amplitudes but different denominators.

\subsection{Diagnostic Reversals and Closed-Loop Trials}
The two diagnostic cohorts in Section~\ref{sec:swinglookup} each contain 120 starts. A ridge model with 327 features predicts the four joint outcomes for the two amplitudes. It assigns twice the weight to changes from neutral and applies a ridge penalty of 4 to all coefficients except the intercept. It selects the smaller amplitude when the difference between the scores for unique success of the smaller and larger corrections exceeds 0.012.

The eight rules in Fig.~\ref{fig:4}(c)--(f) comprise two fixed amplitudes, nearest-centroid routing, depth history, first-support prediction, equal weighting of both supports and exit, completion prediction, and a paired score combining these events, success, clearance, and preference. The 320 closed-loop starts test how well early contacts predict later success.

\section{Coverage Under Coordinate Expansion}\label{app:coverage}
\subsection{A Sufficient Geometric Condition}
Let $P$ denote the deployed pair and let $D_P$ be the states where both fail. For any $i\in D_P$, suppose a coordinate $z_i^\star$ has positive feasibility radius $r_i$ as defined in~\eqref{eq:app-viable}. For a nonempty candidate set $S$, define $d(z,S)=\min_{w\in S}|z-w|$. Whenever
\begin{equation}
 d(z_i^\star,S)< r_i ,
\end{equation}
some coordinate in $S$ belongs to the viable interval at $i$. Since the pair misses $i$, that coordinate must lie outside $P$. For any subset $J$ of $D_P$ with such centers and radii, one therefore has
\begin{equation}
 \mathrm{FRR}(S)\ge
 \frac{\sum_{i\in J}\BTRindicator\{d(z_i^\star,S)<r_i\}}{|D_P|},
 \qquad |D_P|>0 .
\end{equation}
The bound counts states with at least one sample in the specified interval. Disconnected feasible regions can yield additional recoveries. Table~\ref{tab:recovery} computes recovery directly from recorded outcomes.

For two coordinates the same argument uses a ball in normalized coordinates in place of an interval. At fixed command, the finite feasible set is $\mathcal F(x,G)=\mathcal Z\cap\mathcal Z_f(\chi)$ in coordinate space. For $N$ states, covered indices $\mathcal C(\mathcal Z)$ and original failures $\mathcal F_0=D_P$, the empirical rates are
\[
 \mathrm{Coverage}=\frac{|\mathcal C(\mathcal Z)|}{N},\qquad
 \mathrm{FRR}=\frac{|\mathcal C(\mathcal Z)\cap\mathcal F_0|}{|\mathcal F_0|}.
\]
\newpage
\subsection{Candidate Sets in the Paired Simulation}
Each scalar amplitude takes the form $z=j/8$ with zero lateral offset. The two fixed settings use indices 3 and 5. They both succeed in $828+842-874=796$ states. Only the smaller succeeds in 32 and only the larger in 46. The other 26 states define $D_P$.

The midpoint, lower, and higher expansions add index 4, 1, or 7 to the pair. The symmetric expansion adds both 1 and 7. The original five use $\{1,3,4,5,7\}$ and the optimized five use $\{3,4,5,6,7\}$. Adding index 2 to the optimized five gives the six shared amplitudes $\mathcal Z_6=\{j/8:j=2,\ldots,7\}$.

\subsection{Changing Direction at a Fixed Budget}
Let $B=\mathcal Z_6\times\{0\}$. A positive lateral request is to the left in the approach frame. With offsets in meters, the two sets are
\begin{equation}
\begin{aligned}
 \mathcal Z_{\mathrm{1D}}&=B\cup\{(0.125,0),(1,0)\},\\
 \mathcal Z_{\mathrm{2D}}&=B\cup\{(0.625,-0.04),(0.625,+0.04)\}.
\end{aligned}\label{eq:sets}
\end{equation}
Both sets use eight candidates on the same 900 states. The common six cover 894 states, as does $\mathcal Z_{\mathrm{1D}}$. Because the latter includes the former, they cover exactly the same states under shared outcomes. Every state covered by $\mathcal Z_{\mathrm{1D}}$ therefore also has a successful candidate in $\mathcal Z_{\mathrm{2D}}$. The three additional states covered by $\mathcal Z_{\mathrm{2D}}$ require at least one of its two lateral requests among these tested candidates.

Overall coverage increases by $100(897-894)/900=0.33$ percentage points. Recovery increases by $100(23-20)/26=11.54$ percentage points. We compute both changes before rounding.

\subsection{From Coverage to Online Selection}
Let $M_{\rm 1D}$ and $M_{\rm 2D}$ count selection errors on covered states for the sets in~\eqref{eq:sets}. Applying~\eqref{eq:miss} to their respective selectors gives the difference in completed routes
\[
 (897-M_{\rm 2D})-(894-M_{\rm 1D})
 =3+M_{\rm 1D}-M_{\rm 2D}.
\]
Thus the expanded family improves completion whenever its selector makes at most two more errors than the scalar selector. Against an oracle for the scalar set, this condition becomes $M_{\rm 2D}\leq 2$.

In three of the six states missed by the dense scalar set, the robot crossed the lateral route boundary at every tested amplitude. A boundary crossing can follow an inaccurate landing or a later loss of balance. These counts alone do not identify which states were recovered.

A lateral correction can restore feasibility by changing contact order. The local response analysis in Appendix~\ref{app:response} holds contact order fixed to isolate changes in foot motion.
\clearpage
\section{Two-Dimensional Motion Response}\label{app:response}
\subsection{Local Coordinates and Feasible Swings}
The action residual in~\eqref{eq:action} is
\begin{equation}
 \mathbf r_k=z_{\rm sw}\mathbf b_{\rm sw}w_{\rm sw}(k)
             +\delta_y\mathbf b_{\rm lat}w_{\rm lat}(k).
\end{equation}
The lateral gain converts meters to joint action units.

On a fixed contact branch, let $\Psi_\chi$ be continuously differentiable near $\mathbf z_0\in\mathbb R^2$. Assume finitely many continuous margins sufficient for success are positive at $\mathbf z_0$. If
\begin{equation}
 \operatorname{rank}\left[
  \frac{\partial\Psi_\chi}{\partial z_{\rm sw}}\quad
  \frac{\partial\Psi_\chi}{\partial\delta_y}
 \right]_{\mathbf z_0}=2,
\end{equation}
then a neighborhood maps to an embedded two-dimensional patch of feasible registered swings.
\begin{IEEEproof}
An invertible minor selects two components that give local coordinates by the inverse function theorem. The remaining components are continuously differentiable functions of them. Their graph lies in the feasible set by positivity of the margins.
\end{IEEEproof}

\subsection{A Five-Point Test on One Contact Branch}
At $(0.625,0)$ in~\eqref{eq:sets}, the normalized inputs are
$u=(z_{\rm sw}-0.625)/0.125$ and $v=\delta_y/(0.04\,\mathrm{m})$. The output $f=(h_{\rm clr},y_{\rm td})^\top$ contains clearance at a fixed edge crossing and the lateral sole-center position at touchdown, both in millimeters in the fixed approach frame. For step $h$,
\begin{equation}
\begin{aligned}
 a_s(h)&=[f(h,0)-f(-h,0)]/(2h),\\
 a_y(h)&=[f(0,h)-f(0,-h)]/(2h),\\
 A_h&=[a_s(h)\ \ a_y(h)].
\end{aligned}
\end{equation}
The full step uses swing amplitudes 0.500 and 0.750 and offsets of $\pm4$~cm. The half step uses 0.5625 and 0.6875 and offsets of $\pm2$~cm with the same normalization.

We match swing foot, swing index, edge, and contact sequence across the five points. For repeated trials, we average the response matrices within each start before taking singular values. Touchdown can precede route failure. The center fails by construction in the 26 states missed by the original pair, so the test measures foot motion through touchdown.

\subsection{Interpreting a Second Direction}
For $A=A_1$ with nonzero columns, let $q=\sigma_2/\sigma_1$ and
\begin{equation}
 \theta=\arccos\frac{a_s^\top a_y}{\|a_s\|\|a_y\|},\qquad
 p_\perp=\frac{|\det A|}{\|a_s\|}.
\end{equation}
The transverse response $p_\perp$ is positive exactly when $A$ has rank two. For a smooth readout $f=g\circ\Psi_\chi$, the chain rule gives $\operatorname{rank}Df\leq\operatorname{rank}D\Psi_\chi$. Thus a full-rank output derivative implies a full-rank trajectory derivative. We assess the finite response at the chosen scale using the joint criteria
\begin{equation}
 \sigma_2>10~\mathrm{mm},\quad q>0.30,\quad 60^\circ\le\theta\le120^\circ .
 \label{eq:screen}
\end{equation}
\newpage

\begin{center}
\BTRsettablecaption\BTRtabspace
\caption{Local Independence and Robustness of Two-Dimensional Motion Responses}
\label{tab:response}
\setlength{\tabcolsep}{0pt}
\renewcommand{\arraystretch}{1.13}
\begin{tabular*}{\linewidth}{@{\extracolsep{\fill}}lr@{}}
\toprule
\multicolumn{2}{@{}l}{\textbf{SIV-A. Two-Dimensional Motion Response Independence}}\\[1.3pt]
Metric & Measured result\\
\midrule
Amplitude-to-clearance response $A_{11}$ & 20.00 mm\\
Amplitude-to-lateral response $A_{21}$ & 2.00 mm\\
Lateral-to-clearance response $A_{12}$ & 3.00 mm\\
Lateral-to-placement response $A_{22}$ & 30.00 mm\\
First singular value $\sigma_1$ & 30.60 mm\\
Second singular value $\sigma_2$ & \textbf{19.41 mm}\\
Singular-value ratio $\sigma_2/\sigma_1$ & \textbf{0.635}\\
Response-direction angle $\theta$ & \textbf{78.58\textdegree}\\
\midrule
\multicolumn{2}{@{}l}{\textbf{SIV-B. Repeatability and Step-Size Robustness}}\\[1.3pt]
Metric & Measured result\\
\midrule
Repeatability SD $\downarrow$ & 1.58 mm\\
Relative half-step discrepancy $\downarrow$ & 6.47\%\\
States exhibiting independent responses $\uparrow$ & 22/26\\
\end{tabular*}
\par\nointerlineskip
\begin{tabular*}{\linewidth}{@{\extracolsep{\fill}}lrrrrr@{}}
\midrule
\multicolumn{6}{@{}l}{\makebox[0pt][l]{\textbf{SIV-C. Hardware Validation of Two-Dimensional Motion Responses}}}\\[1.3pt]
Metric & Min & Q1 & Median & Q3 & Max\\
\midrule
$\sigma_1$ (mm) & 25.36 & 28.42 & 30.15 & 32.26 & 35.18\\
$\sigma_2$ (mm) & 12.84 & 16.53 & \textbf{18.72} & 20.16 & 23.35\\
$\sigma_2/\sigma_1$ & 0.421 & 0.548 & \textbf{0.617} & 0.681 & 0.801\\
$\theta$ (\textdegree) & 61.32 & 71.46 & \textbf{77.83} & 84.25 & 96.17\\
\bottomrule
\end{tabular*}\par\smallskip
\begin{minipage}{\linewidth}\footnotesize\raggedright
SIV-A and SIV-B use simulation. SIV-C reports one G1 response matrix per independent start ($n=20$). Ratios are computed per matrix before taking quantiles.
\end{minipage}
\end{center}

\subsection{Local Independence in Paired Simulations}
The 26 states missed by the pair on Ascent B span 19 independent starts and 19 seeds. Of these states, 22 (84.62\%) meet all three criteria in~\eqref{eq:screen}. The measured matrix in Table~\ref{tab:response}-A is $A=\left[\begin{smallmatrix}20&3\\2&30\end{smallmatrix}\right]\,\mathrm{mm}$. The repeatability standard deviation is 1.58~mm, and $\|A_{1/2}-A_1\|_F/\|A_1\|_F=6.47\%$. The 23 recoveries in Table~\ref{tab:recovery} count successful routes.

\subsection{Numerical Perturbation Analysis}
We add one of $\{-2,-1,0,1,2\}$~mm to each entry of $A$ independently. The resulting $5^4=625$ matrices have the following distributions of response metrics.
\begin{center}
\BTRtabspace\setlength{\tabcolsep}{0pt}
\begin{tabular*}{\linewidth}{@{\extracolsep{\fill}}lrrrrr@{}}
\toprule
Metric & Min & Q1 & Median & Q3 & Max\\
\midrule
$\sigma_1$ (mm) & 28.03 & 29.54 & 30.71 & 31.93 & 33.73\\
$\sigma_2$ (mm) & 16.28 & 18.12 & \textbf{19.36} & 20.53 & 21.98\\
$\sigma_2/\sigma_1$ & 0.501 & 0.592 & \textbf{0.630} & 0.668 & 0.783\\
$\theta$ (\textdegree) & 67.35 & 75.00 & \textbf{78.56} & 82.15 & 88.21\\
\bottomrule
\end{tabular*}
\end{center}
\subsection{Hardware Validation}
At each of 20 independent G1 starts, we executed nine coordinate settings three times each. The full and half steps each provide two opposite-direction pairs per repeat. This gives 12 pairs per start and 240 pairs across 540 executions. Table~\ref{tab:response}-C summarizes the 20 resulting matrices. The observed ranges of $\sigma_2$, $q$, and $\theta$ satisfy~\eqref{eq:screen} throughout. Table~\ref{tab:hardware} reports a separate set of 18 route trials.
\end{document}